\documentclass[letterpaper]{article} %
\usepackage{aaai2027}  %
\usepackage[hyphens]{url}  %
\usepackage{graphicx} %
\usepackage{natbib}  %
\usepackage{caption} %
\usepackage{algorithm}
\usepackage{algorithmic}

\usepackage{newfloat}
\usepackage{listings}
\DeclareCaptionStyle{ruled}{labelfont=normalfont,labelsep=colon,strut=off} %
\floatstyle{ruled}
\newfloat{listing}{tb}{lst}{}
\floatname{listing}{Listing}

\usepackage{booktabs}
\usepackage{color, colortbl}
\definecolor{Gray}{gray}{0.9}

\usepackage{amsmath}
\usepackage{amssymb}
\usepackage{amsthm}
\usepackage{booktabs}
\usepackage{graphicx}
\newtheorem{theorem}{Theorem}
\newtheorem{proposition}{Proposition}

\newif\ifworkshopnotice
\workshopnoticetrue
\ifworkshopnotice
  \copyrighttext{Accepted at the AAAI-27 Workshop on Multi-Objective and Multi-Task Optimization for Robust AI.}
\fi

\title{Fair Generalization in Medical Imaging: Controlling Worst-Group Risk\\Beyond the Empirical Sample}
\author{
    Yifan Qin\textsuperscript{\rm 1}\equalcontrib,
    Xing Shen\textsuperscript{\rm 1}\equalcontrib,
    Boyu Wang\textsuperscript{\rm 2},
    Changjian Shui\textsuperscript{\rm 1}
}
\affiliations{
    \textsuperscript{\rm 1}University of Ottawa\\
    \textsuperscript{\rm 2}Western University

    yqin092@uottawa.ca, xshen062@uottawa.ca, cshui@uottawa.ca
}

\begin{document}

\maketitle

\begin{abstract}
Medical imaging models can perform unevenly across demographic groups, and low training loss does not ensure low population risk for every group. We study a worst-group sharpness-aware objective that accounts for local changes in group loss under parameter perturbations. Our method, WG-SAM, combines a shared perturbation with a Frank-Wolfe group-weight update and reweighted descent. A PAC-Bayesian analysis bounds worst-group posterior-averaged risk for a bounded evaluation loss, with an additional condition needed to bound the center model's risk. This analysis motivates the exact perturbed objective but does not certify the implemented one-step BCE updates or test AUC. Across the methods in our main comparison on HAM10000, PAPILA, and CheXpert, WG-SAM attains the highest mean worst-group AUC on all three datasets and the highest mean worst-group accuracy on two of them. Single-run imbalance and alternative-partition experiments provide further observations about its behavior, while leaving the proposed geometric mechanism to be tested directly.

\end{abstract}

\begin{links}
    \link{Code and Appendix}{https://github.com/yiifann/wg-sam}
\end{links}

\section{Introduction}

\paragraph{Background.} Machine learning models for medical image diagnosis are deployed across populations that differ in age, sex, and ethnicity. A model that is accurate on average can still perform poorly for a demographic subgroup \citep{zong2023medfair,larrazabal2020gender,seyyedkalantari2021underdiagnosis,shui2023mitigating,shen2025exposing}. Worst-group performance complements average performance by focusing on the group with the largest risk. Group distributionally robust optimization studies worst-group loss and its generalization under regularization \citep{sagawa2020groupdro,duchi2021uniform}. Flat-minima methods target generalization through perturbations or weight averaging \citep{foret2021sam,cha2021swad,izmailov2018swa}, while medical-imaging bias mitigation can act on representations or decision boundaries \citep{tartaglione2021end,wang2020domainind}. MEDFAIR reports that the methods it evaluates do not consistently improve on empirical risk minimization \citep{zong2023medfair}. We investigate a combination of group reweighting and sharpness-aware training in this setting.

\paragraph{Challenge 1: Generalization Within Groups.}
Balancing empirical risk does not by itself balance population risk. In overparameterized models, low worst-group training loss can coexist with poor worst-group generalization, and regularization is important for Group DRO \citep{sagawa2020groupdro}. A group's local loss geometry provides another quantity to consider alongside its empirical loss. \textbf{Our approach: a worst-group sharpness-aware objective.} We combine worst-group reweighting with a penalty for local increases in group loss. This is a motivation for the method, rather than a claim that data scarcity necessarily causes sharpness or that flatness alone ensures generalization.

The distinction is relevant when one demographic group contributes far fewer training examples than another. A sample-averaged objective assigns the smaller group less total weight, whereas a group-averaged objective evaluates its loss on its own scale. Even after this change, two models with similar group training losses can respond differently to parameter perturbations. WG-SAM therefore considers both the level of group loss and its increase within a parameter neighborhood. This adds a local robustness criterion to empirical group reweighting.

\paragraph{Challenge 2: Coupled Group and Parameter Updates.}
The objective has an outer minimization over model parameters and inner maximizations over group weights and parameter perturbations. We use alternating updates for these coupled variables. \textbf{Our approach: Frank-Wolfe group reweighting.} Linearity in the group weights gives a closed-form linear maximization oracle. A diminishing-step update averages the selected group vertices. We analyze this recurrence under an explicit no-reset condition, without claiming convergence of the coupled nonconvex algorithm or asserting that joint maximization necessarily oscillates.

Together, these components define WG-SAM. The exact max-group/max-perturbation objective shares the form of ASGDRO before adaptive normalization \citep{kim2025sil}. Our focus is the particular Frank-Wolfe update and its evaluation in medical imaging. Our contributions are:
\begin{itemize}
\item We combine a shared SAM perturbation, a Frank-Wolfe group-weight update, and reweighted descent (Algorithm~\ref{alg:samfw}). Proposition~\ref{prop:beta} establishes feasibility and diminishing increments for the no-reset recurrence, with convergence conditional on the selected group eventually remaining fixed.
\item We give a PAC-Bayesian bound on worst-group posterior-averaged bounded risk (Theorem~\ref{thm:sam}), retaining Gaussian tails and the exact Gaussian KL term. A local curvature expansion describes perturbed empirical loss under explicit smoothness and stationarity conditions.
\item On three medical imaging benchmarks, WG-SAM achieves the highest mean worst-group AUC among the methods in Table~\ref{tab:three-datasets-results}, and the highest mean worst-group accuracy on two of them. The reported margins are interpreted alongside seed variation.
\item Imbalance, weight-trajectory, and age-partition experiments examine empirical behavior. These observations do not isolate a causal geometric mechanism or establish transfer of a fixed model between fairness definitions.
\end{itemize}

\section{Related Work} \paragraph{Worst-Group and Distributionally Robust Fairness.} Worst-group objectives minimize the largest risk among predefined groups. Group DRO explicitly studies poor worst-group generalization in overparameterized networks and the role of regularization \citep{sagawa2020groupdro}. Just Train Twice \citep{liu2021jtt} upweights examples selected by a first-stage model, while simple data balancing \citep{idrissi2022databalancing} changes their sampling frequencies. These approaches do not assume that training parity automatically transfers to the population. WG-SAM combines a perturbed group-loss objective with a Frank-Wolfe weight update. Its update properties are conditional on the recurrence in Proposition~\ref{prop:beta}, and do not establish superiority over other weighting rules.

\paragraph{Multi-Objective Optimization and the Frank-Wolfe Method.} Scalarizing competing objectives into one adaptively weighted loss is standard in multi-objective and multi-task learning, tracing to steepest descent for multicriteria optimization \citep{fliege2000steepest}. The multiple-gradient descent algorithm \citep{desideri2012mgda} finds a common descent direction as the minimum-norm element in the gradients' convex hull; \citet{sener2018multitask} solve this with a Frank-Wolfe subroutine to learn per-task weights, converging to a Pareto-stationary point; and \citet{lin2019pareto} instead decompose the objective into preference-constrained subproblems to trace out the whole Pareto front rather than a single point. Our objective is linear in $\beta$, so the linear oracle over $\{0,1\}$ reduces to a single comparison between the groups' losses, and the update is a running average tracking the worse group rather than a Pareto compromise or general Frank-Wolfe step; Proposition~\ref{prop:beta} shows directly that this weighting stabilizes without resets once the worst group stops changing.

\paragraph{Sharpness-Aware and Flat-Minima Generalization.} Sharpness-Aware Minimization \citep{foret2021sam} uses parameter perturbations to encourage low loss in a neighborhood of the learned weights. PAC-Bayesian analyses provide a framework for studying perturbed predictors \citep{dziugaite2017nonvacuous}, while SWAD uses dense weight averaging \citep{cha2021swad} and ASAM and GSAM refine sharpness-aware objectives \citep{kwon2021asam,zhuang2022gsam}. These results do not imply that every flatter solution has lower population risk. FairSAM uses reweighted perturbations to address subgroup robustness to corrupted inputs \citep{dai2025fairsam}. ASGDRO has the same max-group/max-perturbation objective as Eq.~\eqref{eq:objective} before adaptive normalization, and its practical implementation also uses a shared perturbation \citep{kim2025sil}. Ji et al.\ select groups by clean loss and regularize their average sharpness gaps using group-specific perturbations \citep{ji2025groupflat}. We distinguish WG-SAM by its Frank-Wolfe weighting and alternating update rule, rather than by claiming a new robust objective or a unique shared perturbation.

\paragraph{Bias Mitigation.} Gender-imbalanced training sets degrade computer-aided diagnosis for the underrepresented sex \citep{larrazabal2020gender}, chest-radiograph classifiers underdiagnose under-served populations \citep{seyyedkalantari2021underdiagnosis}, and similar training-set imbalance biases cardiac MR segmentation accuracy by race and sex \citep{puyolanton2021cardiac}: a model that is equitable in aggregate can still fail a specific subgroup at deployment. \citet{riccilara2022addressing} survey these sources of bias and the mitigations proposed across medical imaging. Closest to our evaluation setting, \citet{zhang2022cxrfairness} benchmark worst-group against group-parity fairness methods on chest radiographs and find simple data balancing hard to beat, echoing the null result MEDFAIR \citep{zong2023medfair} reports for the methods we compare against: EnD \citep{tartaglione2021end}, which disentangles sensitive-attribute information from task-relevant features, and domain-independent training \citep{wang2020domainind}, which decouples subgroup decision boundaries via attribute-specific classifier heads. We evaluate against these methods under the MEDFAIR protocol \citep{zong2023medfair}, which standardizes datasets, backbones, and worst-group metrics for medical-imaging fairness.

\section{Worst-Group Sharpness-Aware Minimization (WG-SAM)} \subsection{Problem Setup}
Let $w\in\mathbb{R}^d$, $d\ge1$, denote the model parameters. We first describe two observed groups $G_1,G_2$, with datasets $\mathcal{S}_k$ of sizes $n_k$. Write $\hat L_k(w)=\hat L_{\mathcal{S}}^{(G_k)}(w)$ for their empirical mean losses and $L_k(w)=L_{\mathcal{D}}^{(G_k)}(w)$ for the corresponding population risks. The training loss is untruncated binary cross-entropy (BCE), without class weights or loss clipping. The bounded evaluation loss used in Theorem~\ref{thm:sam} is defined separately. The worst-group objective is
\begin{equation}
R_{\mathrm{worst}}(w)=\max_{k\in\{1,2\}}L_k(w).
\end{equation}
For fixed group-conditional distributions, this equals the largest expected loss over all mixtures of those distributions. This interpretation motivates protecting the group with the largest risk, but does not imply demographic parity, equalized odds, or robustness to changes within groups.

Using $\max\{a,b\}=\max_{\beta\in[0,1]}[\beta a+(1-\beta)b]$, we consider
\begin{equation}\label{eq:objective}
\min_w\max_{\beta\in[0,1]}\max_{\|\epsilon\|_2\le\rho}
\underbrace{\big[\beta\hat L_1(w+\epsilon)+(1-\beta)\hat L_2(w+\epsilon)\big]}_{\mathcal{L}(\beta,w,\epsilon)}.
\end{equation}
The two inner maxima equal $\max_k\max_{\|\epsilon\|_2\le\rho}\hat L_k(w+\epsilon)$. This exact objective penalizes large group losses and their local increases. For any finite number $K$ of groups, the same identity holds with weights in the probability simplex $\Delta_K$ (appendix).

\begin{figure}[t]
\centering
\includegraphics[width=\columnwidth]{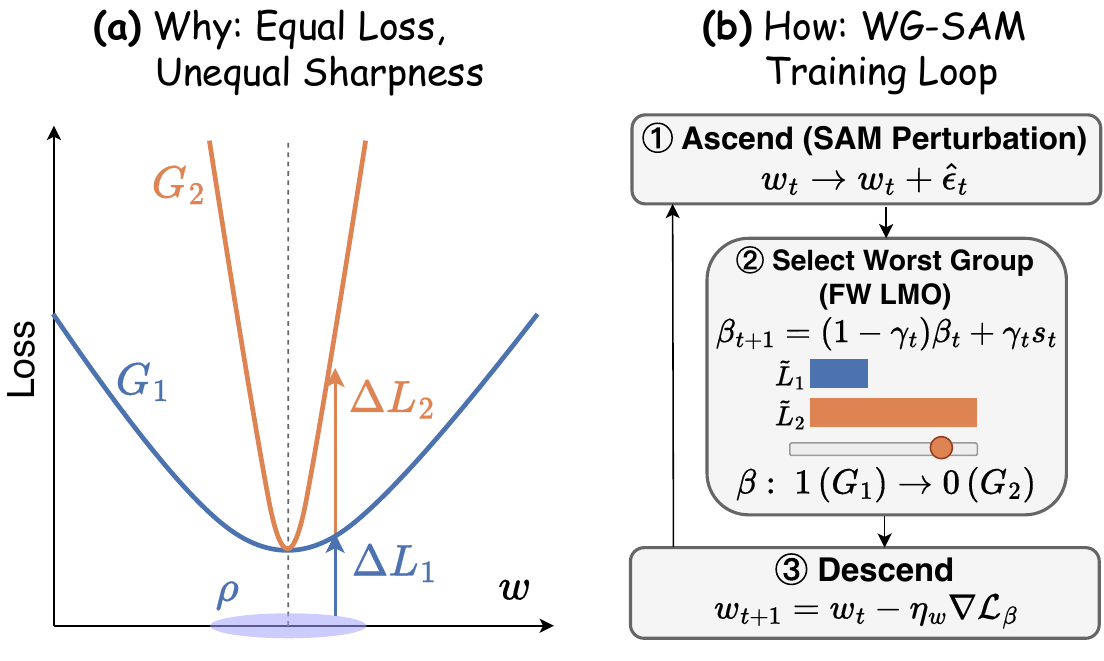}
\caption{WG-SAM alternates a parameter perturbation (1), a Frank-Wolfe group-weight update (2), and reweighted descent (3). Theorem~\ref{thm:sam} concerns an exact perturbed empirical loss for a bounded evaluation loss. The implemented one-step BCE update is an approximation, not a computed population-risk certificate.}
\label{fig:method-overview}
\end{figure}

\subsection{Optimization Algorithm}
We use alternating updates of the perturbation, group weight, and model parameters. Holding $\beta_t$ fixed, a first-order SAM perturbation follows the weighted gradient $g_t=\nabla_w\mathcal{L}(\beta_t,w_t,0)$. We use $\hat\epsilon_t=\rho g_t/(\|g_t\|_2+\xi)$ with $\xi=10^{-12}$, so a zero gradient gives a zero perturbation. This step need not find the exact inner maximum.

Figure~\ref{fig:method-overview} separates the three operations. First, the current weights determine which combination of group gradients forms the perturbation:
\begin{equation}
g_t=\beta_t\nabla\hat L_1(w_t)+(1-\beta_t)\nabla\hat L_2(w_t).
\end{equation}
This is a shared perturbation of the model, rather than a separate perturbed model for each group. The norm constraint limits its size, while the gradient direction comes from the current weighted loss.

At the perturbed point, let $\tilde L_k=\hat L_k(w_t+\hat\epsilon_t)$. The Frank-Wolfe linear maximization oracle \citep{jaggi2013fw} selects a largest-loss group. For two groups, we break ties in favor of $G_1$, corresponding to the lower group ID in the code, and set $s_t=\mathbb{I}[\tilde L_1\ge\tilde L_2]$. The core weight update is
\begin{equation}
\beta_{t+1}=(1-\gamma_t)\beta_t+\gamma_t s_t,\qquad \gamma_t=\frac{2}{t+2}.
\end{equation}
We then descend on the loss at the same perturbation using the new weight. The perturbation is held fixed when differentiating. Algorithm~\ref{alg:samfw} shows the gradient-descent template for a segment with both groups present and no resets.

The third step uses the updated weights to combine gradients evaluated at the perturbed model:
\begin{equation}
\begin{split}
w_{t+1}=w_t-\eta_w\big[&\beta_{t+1}\nabla\hat L_1(w_t+\hat\epsilon_t)\\
&+(1-\beta_{t+1})\nabla\hat L_2(w_t+\hat\epsilon_t)\big].
\end{split}
\end{equation}
The order matters: the old weights construct the perturbation, the perturbed losses select the group vertex, and the new weights determine descent. Thus the weighting responds to loss after perturbation. It is not a fixed inverse-frequency correction, and the group receiving more weight need not be the smaller group.

\begin{algorithm}[t]
\caption{WG-SAM core updates (both groups present, no reset)}
\label{alg:samfw}
\begin{algorithmic}[1]
\REQUIRE group losses $\hat L_1,\hat L_2$; radius $\rho$; learning rate $\eta_w$; steps $T$; $\xi=10^{-12}$
\STATE initialize $w_0$, $\beta_0=1/2$
\FOR{$t=0$ to $T-1$}
    \STATE $g_t\gets\nabla_w\mathcal{L}(\beta_t,w_t,0)$
    \STATE $\hat\epsilon_t\gets\rho g_t/(\|g_t\|_2+\xi)$
    \STATE $\tilde L_k\gets\hat L_k(w_t+\hat\epsilon_t)$ for $k=1,2$
    \STATE $s_t\gets\mathbb{I}[\tilde L_1\ge\tilde L_2]$
    \STATE $\gamma_t\gets2/(t+2)$
    \STATE $\beta_{t+1}\gets(1-\gamma_t)\beta_t+\gamma_t s_t$
    \STATE $w_{t+1}\gets w_t-\eta_w\nabla_w[\beta_{t+1}\tilde L_1+(1-\beta_{t+1})\tilde L_2]$
\ENDFOR
\ENSURE $w_T$
\end{algorithmic}
\end{algorithm}

\paragraph{Minibatches and resets.}
The implementation uses Adam and minibatch group-mean BCE losses. Its reported default resets both weights and the FW counter at each epoch, starting from uniform weights. The step-size index counts completed FW updates, not batches. Only present groups enter the loss, with their weights renormalized to sum to one. If their total stored weight is at most $10^{-12}$, the effective batch weights are uniform. A batch containing one group skips the FW update and counter increment but still updates the model. Sampling is without replacement. These conventions, including finite-$K$ updates and deterministic tie handling, are specified in the appendix. Proposition~\ref{prop:beta} applies to the stated no-reset recurrence, not across epoch resets.

\section{Theoretical Understanding}
\subsection{Posterior-Averaged Generalization Bound}
The analysis uses a predeclared bounded evaluation loss rather than the untruncated BCE training objective. Let $b(w,z)$ be finite, nonnegative BCE, jointly measurable and continuous in $w$, and fix $c>0$ before sampling. Set $\ell_c(w,z)=\min\{b(w,z),c\}/c\in[0,1]$, with population risk $R_k^c(w)=\mathbb{E}_{Z\sim\mathcal D_k}\ell_c(w,Z)$ and empirical risk $\hat R_k^c(w)=n_k^{-1}\sum_{z\in\mathcal S_k}\ell_c(w,z)$.

For this analysis, fix the two group definitions, group distributions, and sample sizes $n_k\ge1$ before sampling. Samples within each group are iid. Independence between groups is not required. Fix $\sigma,\rho>0$ independently of these samples, let $P=\mathcal N(0,\sigma^2I_d)$ and $Q_w=\mathcal N(w,\sigma^2I_d)$, and define
\begin{align*}
\tau&=\Pr_{e\sim P}[\|e\|_2>\rho],\\
M_k(w)&=\max_{\|e\|_2\le\rho}\hat R_k^c(w+e).
\end{align*}

\begin{theorem}[Worst-group posterior-risk bound]\label{thm:sam}
Under the preceding assumptions, fix $\delta\in(0,1)$. With probability at least $1-\delta$ over the group samples, simultaneously for all $w\in\mathbb R^d$,
\begin{align}
&\max_{k\in\{1,2\}}\mathbb E_{v\sim Q_w}R_k^c(v)\notag\\
&\quad\le\max_{k\in\{1,2\}}\big[(1-\tau)M_k(w)+\tau+C_k(w)\big],\label{eq:repaired-bound}\\
&C_k(w)=\sqrt{\frac{\|w\|_2^2/(2\sigma^2)+\log(2n_k/\delta)+2}{2n_k-1}}.\label{eq:repaired-complexity}
\end{align}
\end{theorem}

\paragraph{Proof sketch.}
Apply the bounded-loss PAC-Bayesian bound of \citet[Theorem~2]{mcallester1999pacbayes} separately to each group at failure probability $\delta/2$. For $n_k\ge2$, the exact Gaussian divergence is $\mathrm{KL}(Q_w\|P)=\|w\|_2^2/(2\sigma^2)$. Boundedness gives $\mathbb E_{Q_w}\hat R_k^c\le(1-\tau)M_k+\tau$, retaining the Gaussian tail. A union bound gives a common event for both groups and all $w$. If $n_k=1$, then $C_k(w)>1$ and the group inequality follows directly from $R_k^c\le1$. The appendix gives the complete proof and a finite-$K$, finite-prior-grid extension.

\paragraph{Scope of the bound.}
The left side is a maximum of posterior-averaged risks. To bound the center model's risk $\max_k R_k^c(w)$ by the same right side, one additionally needs
\begin{equation}\label{eq:center-condition}
R_k^c(w)\le\mathbb E_{v\sim Q_w}R_k^c(v)\quad\text{for every }k.
\end{equation}
This population condition, also used in related SAM analysis \citep{foret2021sam}, is not established for our trained models. The bound concerns the bounded evaluation loss, not raw BCE or AUC, and can be numerically vacuous. Gaussian tails remain positive even when $\rho=\sigma\sqrt d$. The complexity depends on the learned parameter norm as well as the per-group sample sizes, so reducing the empirical term alone does not ensure a decrease in the bound. The theorem also does not imply that adding majority-group data cannot help a learned model. Finally, the one-step minibatch objective is not the exact full-sample maximum $M_k$, and cannot substitute for it in a risk certificate.

\paragraph{Interpreting the terms.}
The empirical term $M_k$ measures the largest bounded group loss within the perturbation ball. It is sensitive both to the loss at the center and to increases nearby. The tail term accounts for Gaussian perturbations outside this ball, where boundedness supplies the upper bound of one. The complexity term records the cost of selecting a posterior centered at the learned parameters and the number of observations available for that group. In particular, pooling the sample counts would conceal the different statistical support available to the two groups.

For fixed $w$ and $\sigma$, enlarging $\rho$ cannot decrease $M_k$ and cannot increase $\tau$. These opposing effects describe a tradeoff between the size of the empirical neighborhood and the probability left outside it. They do not give a monotone bound in $\rho$, since the empirical and tail terms change together. This interpretation motivates studying neighborhood losses while preserving the distinction between the exact bounded-risk analysis and its practical training approximation.

\subsection{Local Group-Loss Geometry}
A local expansion helps interpret the perturbed empirical objective under additional smoothness assumptions. Fix $w$ where a group loss $\hat L_k$ is $C^2$ in a neighborhood, and let $g_k=\nabla\hat L_k(w)$ and $H_k=\nabla^2\hat L_k(w)$. Define $S_{\rho,k}(w)=\max_{\|\epsilon\|_2\le\rho}[\hat L_k(w+\epsilon)-\hat L_k(w)]$. A uniform Taylor remainder yields, as $\rho\downarrow0$,
\begin{equation}\label{eq:hessian}
S_{\rho,k}(w)=\max_{\|\epsilon\|_2\le\rho}
\left[g_k^\top\epsilon+\tfrac12\epsilon^\top H_k\epsilon\right]+o(\rho^2).
\end{equation}
At a group-stationary point, $g_k=0$, this becomes
\begin{equation}
S_{\rho,k}(w)=\tfrac12\rho^2\max\{\lambda_{\max}(H_k),0\}+o(\rho^2).
\end{equation}
The maximum with zero is necessary because the perturbation ball includes the origin. If $g_k\ne0$ is fixed, the leading term is instead $\rho\|g_k\|_2+O(\rho^2)$. Merely describing a gradient as small does not justify dropping it.

For fixed $\beta$, the scalarized Hessian is $H_\beta=\beta H_1+(1-\beta)H_2$. Its largest eigenvalue need not be the same weighted average of the groups' largest eigenvalues, and scalarized stationarity does not imply groupwise stationarity. The expansion is conditional on local $C^2$ regularity, which is not automatic at ReLU or clipping kinks. It does not prove that minority-group scarcity causes sharpness or that the implemented perturbation finds a curvature maximizer. The appendix supplies the uniform-remainder argument.

\subsection{Properties of the Group-Weight Update}
The following statement concerns the binary recurrence itself. It allows an arbitrary selected-group sequence and separates diminishing increments from conditional convergence.

\begin{proposition}\label{prop:beta}
Let $\beta_0\in[0,1]$, $s_t\in\{0,1\}$, and $\beta_{t+1}=(1-\gamma_t)\beta_t+\gamma_t s_t$ with $\gamma_t=2/(t+2)$ for $t=0,1,\ldots$, without resets of either state or index. Then $\beta_t\in[0,1]$ and $|\beta_{t+1}-\beta_t|\le2/(t+2)$. If $s_t=s^\star$ for all $t\ge T$, then, for $t\ge\max\{T,1\}$,
\[
\beta_t-s^\star=\frac{T(T+1)}{t(t+1)}(\beta_T-s^\star).
\]
For fixed $T$, the error is $O(t^{-2})$.
\end{proposition}

\begin{proof}
Convexity preserves $[0,1]$, and $|\beta_{t+1}-\beta_t|=\gamma_t|s_t-\beta_t|\le\gamma_t$. For $T\ge1$, telescope $\prod_{j=T}^{t-1}j/(j+2)=T(T+1)/(t(t+1))$. If $T=0$, then $\gamma_0=1$ gives $\beta_1=s^\star$ and the error is zero thereafter.
\end{proof}

Vanishing increments alone do not imply convergence when the selected group keeps changing. The first step has $\gamma_0=1$, so the update can move directly to a vertex. Epoch resets restart both the state and index, and the proposition gives no across-reset convergence guarantee. It also gives no convergence or stationarity guarantee for the coupled model and weight iterates. In particular, a fixed-weight SAM argument cannot establish convergence when both the weights and perturbations evolve.

\section{Experiments}

We conduct three sets of experiments to comprehensively evaluate the effectiveness and behavior of our proposed method. Specifically, our experiments are designed to answer the following research questions: 

(RQ1) Can our method improve worst-group performance across different medical imaging datasets? (RQ2) How does our method behave under varying levels of group imbalance, and how does its dynamic group-weighting mechanism operate during training? (RQ3) Does our method remain effective when fairness is evaluated with respect to a different sensitive attribute?

To address these, we first compare our method with relevant baselines on three medical imaging datasets: HAM10000 \citep{tschandl2018ham10000}, PAPILA \citep{kovalyk2022papila}, and CheXpert \citep{irvin2019chexpert}. We then conduct a controlled group-imbalance experiment on CheXpert by varying the number of samples from one group while keeping the size of the other group fixed. Finally, we evaluate the methods on HAM10000 using both sex and age as sensitive attributes. Together, these experiments examine the ability of our method across datasets, group distributions, and sensitive attributes. All experiments are conducted on one Nvidia Tesla T4 GPU with CUDA 12.8.

\subsection{Comparison with Existing Methods} We first evaluate the overall effectiveness of our method on HAM10000, PAPILA, and CheXpert. We follow the data preprocessing pipeline of the MEDFAIR benchmark \citep{zong2023medfair}. We compare WG-SAM with empirical risk minimization (ERM) and six representative baselines: Sharpness-Aware Minimization (SAM) \citep{foret2021sam}, Entangling and Disentangling (EnD) \citep{tartaglione2021end}, Stochastic Weight Averaging Densely (SWAD) \citep{cha2021swad}, the domain-independent classifier (DomainInd) \citep{wang2020domainind}, Group Distributionally Robust Optimization (Group DRO) \citep{sagawa2020groupdro}, and Adaptive Sharpness-Aware Group Distributionally Robust Optimization (ASGDRO) \citep{kim2025sil}. ResNet-18~\citep{he2016deep} is used as the backbone for all methods. We conduct a hyperparameter sweep over the learning rate for all methods and the perturbation radius $\rho$ for perturbation-based methods (details in appendix). We report the average over three random seeds, with the standard deviation in parentheses. The comparison considers both overall and worst-group performance, measured by accuracy (ACC) and the area under the ROC curve (AUC), allowing us to assess whether each method improves performance for the most disadvantaged group without substantially compromising performance on the full test population. The results are summarized in Table~\ref{tab:three-datasets-results}.

All methods are run for a maximum of 50 epochs on PAPILA, and 20 epochs on HAM10000 and CheXpert. A batch size of 32 is utilized for training on all datasets. An early stopping patience of 10 epochs is utilized for training on PAPILA, while 5 epochs for HAM10000 and CheXpert. We set the learning rate to $5\times10^{-5}$, the weight decay to $1\times10^{-4}$. The perturbation radius $\rho$ is tuned separately for each dataset and is set to $5\times10^{-2}$, $1.2\times10^{-2}$, and $1\times10^{-2}$ for HAM10000, PAPILA, and CheXpert, respectively. All three experiments use sex as the sensitive attribute and formulate the prediction task as binary classification (details in appendix).

\begin{table*}[!t]
\centering
\small
\setlength{\tabcolsep}{10pt}
\begin{tabular}{lcccc}
\toprule
\hspace{0.5em}Method
& Overall AUC
& Worst-group AUC
& Overall ACC
& Worst-group ACC \\
\midrule

\rowcolor{Gray} \multicolumn{5}{l}{\textbf{PAPILA}} \\
\hspace{0.5em}ERM
& 79.97 (2.73)
& 71.13 (2.97)
& 75.40 (3.64)
& 68.52 (4.24) \\

\hspace{0.5em}SAM
& 82.94 (1.70)
& 75.30 (4.49)
& 81.75 (1.82)
& 78.70 (3.21) \\

\hspace{0.5em}EnD
& \cellcolor{yellow!20}83.72 (1.64)
& 75.45 (2.68)
& 75.79 (0.69)
& 63.89 (0.00) \\

\hspace{0.5em}SWAD
& 83.20 (0.34)
& 75.30 (5.74)
& 78.57 (5.95)
& 75.00 (12.73) \\

\hspace{0.5em}DomainInd
& \cellcolor{green!20}\textbf{84.71 (1.85)}
& 73.66 (3.65)
& 81.35 (1.37)
& 72.22 (0.00) \\

\hspace{0.5em}Group DRO
& 80.89 (1.20)
& 73.51 (2.20)
& 78.17 (4.18)
& 74.07 (6.99) \\

\hspace{0.5em}ASGDRO
& 83.39 (1.29)
& \cellcolor{yellow!20}75.45 (1.34)
& \cellcolor{yellow!20}82.14 (1.19)
& \cellcolor{yellow!20}78.70 (1.60) \\

\hspace{0.5em}WG-SAM (Ours)
& 83.44 (1.25)
& \cellcolor{green!20}\textbf{75.60 (2.11)}
& \cellcolor{green!20}\textbf{82.94 (1.37)}
& \cellcolor{green!20}\textbf{80.56 (2.78)} \\

\midrule

\rowcolor{Gray} \multicolumn{5}{l}{\textbf{HAM10000}} \\
\hspace{0.5em}ERM
& 90.00 (1.06)
& \cellcolor{yellow!20}89.82 (1.57)
& 86.99 (1.26)
& 85.70 (0.56) \\

\hspace{0.5em}SAM
& 88.22 (1.25)
& 86.74 (1.60)
& 84.36 (1.21)
& 82.44 (1.01) \\

\hspace{0.5em}EnD
& 86.55 (0.80)
& 85.41 (1.95)
& 83.97 (4.00)
& 82.14 (4.87) \\

\hspace{0.5em}SWAD
& \cellcolor{green!20}\textbf{91.06 (0.36)}
& 89.77 (0.50)
& \cellcolor{yellow!20}87.69 (1.62)
& 85.76 (2.15) \\

\hspace{0.5em}DomainInd
& 88.99 (0.88)
& 88.75 (1.71)
& 86.69 (1.10)
& 85.70 (1.01) \\

\hspace{0.5em}Group DRO
& 89.47 (0.98)
& 89.28 (1.93)
& 87.36 (1.04)
& 86.13 (1.11) \\

\hspace{0.5em}ASGDRO
& 89.81 (1.28)
& 88.98 (1.28)
& \cellcolor{green!20}\textbf{88.02 (0.61)}
& \cellcolor{green!20}\textbf{87.35 (0.38)} \\

\hspace{0.5em}WG-SAM (Ours)
& \cellcolor{yellow!20}90.91 (0.35)
& \cellcolor{green!20}\textbf{90.27 (0.63)}
& 87.52 (2.58)
& \cellcolor{yellow!20}86.43 (2.40) \\

\midrule

\rowcolor{Gray} \multicolumn{5}{l}{\textbf{CheXpert}} \\
\hspace{0.5em}ERM
& 94.40 (0.26)
& 94.35 (0.34)
& 89.64 (0.28)
& 88.98 (0.39) \\

\hspace{0.5em}SAM
& 94.61 (0.92)
& \cellcolor{yellow!20}94.74 (1.19)
& 90.08 (0.34)
& \cellcolor{yellow!20}89.74 (0.43) \\

\hspace{0.5em}EnD
& 93.98 (1.25)
& 93.50 (1.68)
& \cellcolor{yellow!20}90.41 (0.19)
& 89.50 (0.99) \\

\hspace{0.5em}SWAD
& \cellcolor{yellow!20}94.70 (0.41)
& 94.40 (0.68)
& 89.69 (0.66)
& 89.24 (1.94) \\

\hspace{0.5em}DomainInd
& 94.04 (0.77)
& 93.30 (0.93)
& 89.69 (1.07)
& 88.58 (1.18)\\

\hspace{0.5em}Group DRO
& 93.80 (0.68)
& 93.28 (0.78)
& 89.42 (1.10)
& 89.24 (1.14)\\

\hspace{0.5em}ASGDRO
& 93.24 (1.12)
& 93.26 (1.40)
& 88.70 (1.24)
& 88.58 (1.72)\\

\hspace{0.5em}WG-SAM (Ours)
& \cellcolor{green!20}\textbf{95.59 (0.07)}
& \cellcolor{green!20}\textbf{95.51 (0.39)}
& \cellcolor{green!20}\textbf{91.17 (0.09)}
& \cellcolor{green!20}\textbf{90.81 (0.60)} \\

\bottomrule
\end{tabular}
\caption{Test performance ($\times 10^2$) on PAPILA, HAM10000, and CheXpert datasets, reported as mean (standard deviation). Green and yellow cells highlight the best performance and the second-best performance, respectively. If the mean performance is the same, the lower standard deviation will be treated as better results.}
\label{tab:three-datasets-results}
\end{table*}

Table~\ref{tab:three-datasets-results} shows that WG-SAM obtains the best mean worst-group AUC and the best mean worst-group accuracy on all three datasets, except the worst-group accuracy on HAM10000 (the second best), while largely preserving overall predictive utility. On PAPILA, it achieves the best worst-group AUC ($75.60$) together with the best overall and worst-group accuracy ($82.94$ and $80.56$), although DomainInd retains the highest overall AUC. On HAM10000, it obtains the best worst-group AUC ($90.27$) and the second best worst-group accuracy ($86.43$), while its overall AUC and accuracy remain within $0.2$ and $0.5$ points of the best-performing results. The strongest result appears on CheXpert, where WG-SAM ranks first across all four metrics, improving worst-group AUC from the second-best $94.74$ to $95.51$ and worst-group accuracy from $89.74$ to $90.81$.

Reporting both overall and worst-group metrics is useful because an improvement on one does not determine the other. On PAPILA, for example, the best overall AUC belongs to DomainInd, while WG-SAM has the best worst-group AUC. On HAM10000, SWAD leads on overall metrics but does not lead on the worst-group metrics. These comparisons make the evaluation criterion explicit: protecting the lower-performing demographic group while also reporting predictive utility across the full test population.

\subsection{Behavior Under Group Imbalance} We examine performance under increasing training-group imbalance by fixing the number of male CheXpert samples at 4,000 and reducing the number of female samples from a $10{:}1$ to a $100{:}1$ male-to-female ratio. Each configuration is trained as a single run rather than averaged over seeds. This study tests behavior under scarcity, but does not directly measure whether scarcity changes group curvature.

The four subsets contain 400, 200, 80, and 40 female training samples. Validation and test sets remain fixed across ratios, so changes in their composition do not account for the differences between settings. We use the same WG-SAM configuration across these four ratios, including $\rho=0.05$, rather than tuning it separately for each imbalance level. The appendix reports the split sizes and remaining training settings. This design isolates a change in training-group composition while also reducing the total number of training examples.

\begin{figure}[t]
\centering
\includegraphics[width=0.75\columnwidth]{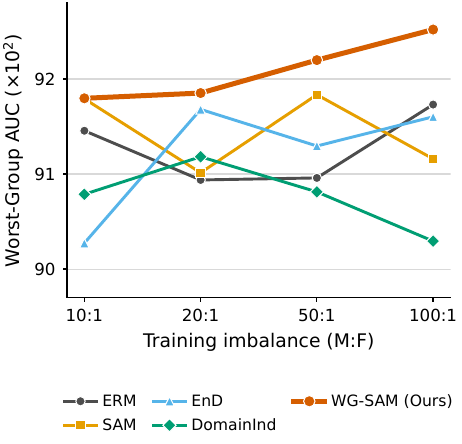}
\caption{Worst-group AUC on CheXpert as the training Male:Female (M:F) imbalance increases. WG-SAM is level with the strongest baseline at $10{:}1$ and separates from all of them as the minority group is made scarcer.}
\label{fig:chexpert-ratio}
\end{figure}

Figure~\ref{fig:chexpert-ratio} shows that WG-SAM matches the strongest baseline at the mildest imbalance and has the highest worst-group AUC at the more severe ratios. Its AUC rises from $91.80$ at $10{:}1$ to $92.52$ at $100{:}1$, while the baselines fluctuate or decline. The margin over the strongest baseline at each ratio widens to roughly $0.8$ AUC points. This single-run pattern is compatible with the motivation for group-aware regularization, but does not establish that every baseline margin widens monotonically or that the improvement is caused by reduced sharpness.

\begin{figure}[t]
\centering
\includegraphics[width=0.9\columnwidth]{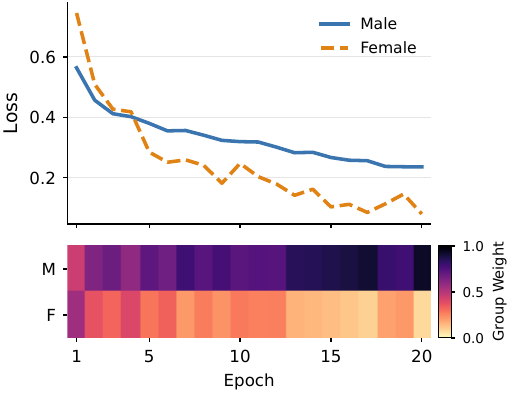}
\caption{Per-group loss (top) and group weight $\beta$ (bottom) over training on CheXpert at a $20{:}1$ imbalance. The epoch-level weight shifts from Female (F) to Male (M) as the loss ordering changes. These summaries do not establish stability of individual minibatch updates.}
\label{fig:beta-heatmap}
\end{figure}

We next inspect the group-weight trajectory in a single CheXpert run at a $20{:}1$ ratio (4,000 male and 200 female samples). Figure~\ref{fig:beta-heatmap} plots per-group training losses and epoch-level weights. These summaries describe training behavior; they do not test the no-reset, per-update convergence statement in Proposition~\ref{prop:beta}.

The female group starts with the larger loss and initially receives greater weight. As its loss falls below the male group's, the recorded weight shifts toward the male group, reaching approximately $0.93$ in the final epoch. This illustrates that the weighting responds to group loss rather than permanently favoring the smaller group. Smooth epoch-level summaries do not rule out abrupt minibatch updates, particularly because the FW counter resets each epoch. The plot is not evidence of coupled convergence or of greater stability than an untested alternative update.

This distinction matters for interpreting demographic reweighting. A fixed balancing rule depends on group counts, which remain constant within this run. The learned weights can instead change as the model's relative performance changes. The loss and weight plots should therefore be read together: a large weight indicates the training procedure's current emphasis, not an intrinsic property of that demographic group or a direct estimate of its test-time risk.

\subsection{Training Under Alternative Sensitive Attributes} 
\begin{figure}[!htbp]
\centering
\includegraphics[width=0.7\columnwidth]{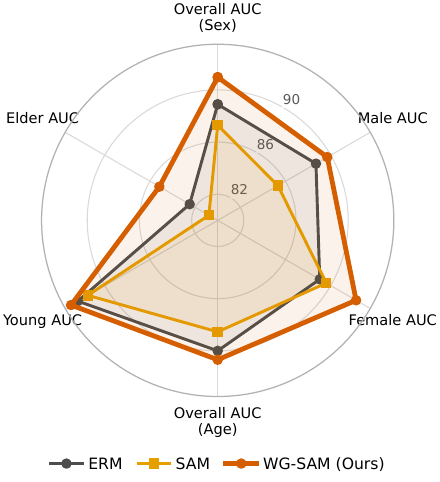}
\caption{Per-subgroup test AUC on HAM10000 under two different sensitive attributes. WG-SAM encloses both ERM and SAM on all six axes, with the largest margin on the elder group, the weakest subgroup overall.}
\label{fig:ham-radar}
\end{figure}

Finally, we examine whether the improvement is specific to one definition of demographic groups. Using HAM10000, we evaluate fairness with respect to both sex and age, comparing ERM, SAM, and WG-SAM. The configuration is unchanged from the first experiment, except that $\rho$ is retuned for the age-based grouping. Age is binarized at 60 years, with patients under 60 forming the younger group and patients aged 60 or older the elder group. Figure~\ref{fig:ham-radar} reports the result on six axes: overall, male, and female AUC under the sex partition, and overall, younger, and elder AUC under the age partition. Each value comes from a single run per configuration rather than a seed average, so the absolute numbers differ slightly from those in Table~\ref{tab:three-datasets-results}.

WG-SAM has higher AUC than both baselines on each reported axis. For the elder group, it reaches $85.16$ versus $82.48$ for ERM and $80.78$ for SAM, a margin of $2.68$ points over the stronger baseline. For the female group, the corresponding values are $92.25$, $89.03$, and $89.61$. These runs support applicability under a different group partition. Because the models are retrained and $\rho$ is retuned, they do not establish transfer of a fixed model between fairness definitions. Nor do these performance comparisons alone isolate the effect of group-loss geometry.

\section{Limitations}
WG-SAM requires observed group labels during training. The analysis conditions on the specified group partition and does not provide a guarantee for latent true groups when recorded labels are noisy. The finite-group formulation extends to $K>2$, but this algebraic extension is not a guarantee for continuous sensitive attributes. Missing or noisy metadata require additional assumptions or methods \citep{hashimoto2018fairness,shui2023mitigating}.

Theorem~\ref{thm:sam} assumes within-group iid samples from fixed group-conditional distributions. Repeated images from a patient cannot simply be counted as independent observations. In particular, the audited CheXpert split is image-level and includes patients in both training and test sets, so it does not establish performance on unseen patients. The theory does not cover arbitrary within-group changes across hospitals or acquisition systems. Its bounded-loss posterior guarantee, unverified center-risk condition, and potential vacuity limit its interpretation as an explanation of the reported BCE training and AUC results.

Each WG-SAM step needs two gradient computations, one to form the perturbation and one to descend at the perturbed point, so its per-step cost is comparable to SAM and roughly twice that of ERM. The Frank-Wolfe update adds only a scalar comparison between two group losses that are already evaluated at the perturbed point, so it is not itself a significant cost. For settings where the doubled step cost is prohibitive, the efficient SAM variants developed for the aggregate objective are a natural starting point.

\section{Conclusion} WG-SAM combines a worst-group perturbed-loss objective with a Frank-Wolfe weighting step and reweighted descent. Its PAC-Bayesian analysis bounds posterior-averaged risk for a bounded evaluation loss, retains Gaussian tails and the exact KL term, and requires an additional condition for a center-model guarantee. The weight recurrence has conditional convergence properties without establishing convergence of the coupled training algorithm. The reported medical-imaging experiments show promising mean worst-group performance and motivate further controlled tests of the update design and group-loss geometry. They do not provide population-risk certificates or guarantees under arbitrary deployment shifts.

\section*{Acknowledgments}
\label{sec:acknowledgments}

This work was supported in part by the Natural Sciences and Engineering Research Council of Canada, in part by the Digital Research Alliance of Canada, and in part by the Faculty of Engineering at the University of Ottawa.

\bibliography{mybib}

\begin{thebibliography}{34}
\providecommand{\natexlab}[1]{#1}

\bibitem[{Cha et~al.(2021)Cha, Chun, Lee, Cho, Park, Lee, and
  Park}]{cha2021swad}
Cha, J.; Chun, S.; Lee, K.; Cho, H.-C.; Park, S.; Lee, Y.; and Park, S. 2021.
\newblock Swad: Domain generalization by seeking flat minima.
\newblock \emph{Advances in Neural Information Processing Systems}, 34:
  22405--22418.

\bibitem[{Dai et~al.(2026)Dai, Ji, Ma, and Wu}]{dai2025fairsam}
Dai, Y.; Ji, J.; Ma, X.; and Wu, Y. 2026.
\newblock Fair{SAM}: Fair Classification on Corrupted Image Data Through
  Sharpness-Aware Minimization.
\newblock \emph{Transactions on Machine Learning Research}.

\bibitem[{D{\'e}sid{\'e}ri(2012)}]{desideri2012mgda}
D{\'e}sid{\'e}ri, J.-A. 2012.
\newblock Multiple-gradient descent algorithm (MGDA) for multiobjective
  optimization.
\newblock \emph{Comptes Rendus. Math{\'e}matique}, 350(5-6): 313--318.

\bibitem[{Duchi and Namkoong(2021)}]{duchi2021uniform}
Duchi, J.~C.; and Namkoong, H. 2021.
\newblock Learning models with uniform performance via distributionally robust
  optimization.
\newblock \emph{The Annals of Statistics}, 49(3): 1378--1406.

\bibitem[{Dziugaite and Roy(2017)}]{dziugaite2017nonvacuous}
Dziugaite, G.~K.; and Roy, D.~M. 2017.
\newblock Computing Nonvacuous Generalization Bounds for Deep (Stochastic)
  Neural Networks with Many More Parameters than Training Data.
\newblock In \emph{Proceedings of the Thirty-Third Conference on Uncertainty in
  Artificial Intelligence}.

\bibitem[{Fliege and Svaiter(2000)}]{fliege2000steepest}
Fliege, J.; and Svaiter, B.~F. 2000.
\newblock Steepest descent methods for multicriteria optimization.
\newblock \emph{Mathematical methods of operations research}, 51(3): 479--494.

\bibitem[{Foret et~al.(2021)Foret, Kleiner, Mobahi, and
  Neyshabur}]{foret2021sam}
Foret, P.; Kleiner, A.; Mobahi, H.; and Neyshabur, B. 2021.
\newblock Sharpness-aware Minimization for Efficiently Improving
  Generalization.
\newblock In \emph{International Conference on Learning Representations}.

\bibitem[{Hashimoto et~al.(2018)Hashimoto, Srivastava, Namkoong, and
  Liang}]{hashimoto2018fairness}
Hashimoto, T.; Srivastava, M.; Namkoong, H.; and Liang, P. 2018.
\newblock Fairness Without Demographics in Repeated Loss Minimization.
\newblock In \emph{International Conference on Machine Learning}. PMLR.

\bibitem[{He et~al.(2016)He, Zhang, Ren, and Sun}]{he2016deep}
He, K.; Zhang, X.; Ren, S.; and Sun, J. 2016.
\newblock Deep residual learning for image recognition.
\newblock In \emph{Proceedings of the IEEE Conference on Computer Vision and
  Pattern Recognition}, 770--778.

\bibitem[{Idrissi et~al.(2022)Idrissi, Arjovsky, Pezeshki, and
  Lopez-Paz}]{idrissi2022databalancing}
Idrissi, B.~Y.; Arjovsky, M.; Pezeshki, M.; and Lopez-Paz, D. 2022.
\newblock Simple data balancing achieves competitive worst-group-accuracy.
\newblock In \emph{Conference on Causal Learning and Reasoning}, 336--351.
  PMLR.

\bibitem[{Irvin et~al.(2019)Irvin, Rajpurkar, Ko, Yu, Ciurea-Ilcus, Chute,
  Marklund, Haghgoo, Ball, Shpanskaya et~al.}]{irvin2019chexpert}
Irvin, J.; Rajpurkar, P.; Ko, M.; Yu, Y.; Ciurea-Ilcus, S.; Chute, C.;
  Marklund, H.; Haghgoo, B.; Ball, R.; Shpanskaya, K.; et~al. 2019.
\newblock Chexpert: A large chest radiograph dataset with uncertainty labels
  and expert comparison.
\newblock In \emph{Proceedings of the AAAI Conference on Artificial
  Intelligence}, volume~33, 590--597.

\bibitem[{Izmailov et~al.(2018)Izmailov, Podoprikhin, Garipov, Vetrov, and
  Wilson}]{izmailov2018swa}
Izmailov, P.; Podoprikhin, D.; Garipov, T.; Vetrov, D.; and Wilson, A.~G. 2018.
\newblock Averaging Weights Leads to Wider Optima and Better Generalization.
\newblock In \emph{Proceedings of the 34th Conference on Uncertainty in
  Artificial Intelligence}.

\bibitem[{Jaggi(2013)}]{jaggi2013fw}
Jaggi, M. 2013.
\newblock Revisiting Frank-Wolfe: Projection-free sparse convex optimization.
\newblock In \emph{International Conference on Machine Learning}, 427--435.
  PMLR.

\bibitem[{Ji et~al.(2025)Ji, Moon, Shin, and Hong}]{ji2025groupflat}
Ji, S.; Moon, S.; Shin, J.; and Hong, S. 2025.
\newblock Achieving Distributional Robustness with Group-Wise Flat Minima.
\newblock \emph{Mathematics}, 13(20): 3343.

\bibitem[{Kim et~al.(2025)Kim, Park, Lim, Jung, Muandet, and Song}]{kim2025sil}
Kim, T.; Park, S.; Lim, S.; Jung, Y.; Muandet, K.; and Song, K. 2025.
\newblock Sufficient invariant learning for distribution shift.
\newblock In \emph{Proceedings of the IEEE/CVF Conference on Computer Vision
  and Pattern Recognition}, 4958--4967. IEEE.

\bibitem[{Kovalyk et~al.(2022)Kovalyk, Morales-S{\'a}nchez, Verd{\'u}-Monedero,
  Sell{\'e}s-Navarro, Palaz{\'o}n-Cabanes, and
  Sancho-G{\'o}mez}]{kovalyk2022papila}
Kovalyk, O.; Morales-S{\'a}nchez, J.; Verd{\'u}-Monedero, R.;
  Sell{\'e}s-Navarro, I.; Palaz{\'o}n-Cabanes, A.; and Sancho-G{\'o}mez, J.-L.
  2022.
\newblock PAPILA: Dataset with fundus images and clinical data of both eyes of
  the same patient for glaucoma assessment.
\newblock \emph{Scientific Data}, 9(1): 291.

\bibitem[{Kwon et~al.(2021)Kwon, Kim, Park, and Choi}]{kwon2021asam}
Kwon, J.; Kim, J.; Park, H.; and Choi, I.~K. 2021.
\newblock {ASAM}: Adaptive Sharpness-Aware Minimization for Scale-Invariant
  Learning of Deep Neural Networks.
\newblock In \emph{International Conference on Machine Learning}, 5905--5914.
  PMLR.

\bibitem[{Larrazabal et~al.(2020)Larrazabal, Nieto, Peterson, Milone, and
  Ferrante}]{larrazabal2020gender}
Larrazabal, A.~J.; Nieto, N.; Peterson, V.; Milone, D.~H.; and Ferrante, E.
  2020.
\newblock Gender imbalance in medical imaging datasets produces biased
  classifiers for computer-aided diagnosis.
\newblock \emph{Proceedings of the National Academy of Sciences}, 117(23):
  12592--12594.

\bibitem[{Lin et~al.(2019)Lin, Zhen, Li, Zhang, and Kwong}]{lin2019pareto}
Lin, X.; Zhen, H.-L.; Li, Z.; Zhang, Q.-F.; and Kwong, S. 2019.
\newblock Pareto multi-task learning.
\newblock \emph{Advances in Neural Information Processing Systems}, 32.

\bibitem[{Liu et~al.(2021)Liu, Haghgoo, Chen, Raghunathan, Koh, Sagawa, Liang,
  and Finn}]{liu2021jtt}
Liu, E.~Z.; Haghgoo, B.; Chen, A.~S.; Raghunathan, A.; Koh, P.~W.; Sagawa, S.;
  Liang, P.; and Finn, C. 2021.
\newblock Just train twice: Improving group robustness without training group
  information.
\newblock In \emph{International Conference on Machine Learning}, 6781--6792.
  PMLR.

\bibitem[{McAllester(1999)}]{mcallester1999pacbayes}
McAllester, D.~A. 1999.
\newblock PAC-Bayesian model averaging.
\newblock In \emph{Proceedings of the Twelfth Annual Conference on
  Computational Learning Theory}, 164--170.

\bibitem[{Puyol-Ant{\'o}n et~al.(2021)Puyol-Ant{\'o}n, Ruijsink, Piechnik,
  Neubauer, Petersen, Razavi, and King}]{puyolanton2021cardiac}
Puyol-Ant{\'o}n, E.; Ruijsink, B.; Piechnik, S.~K.; Neubauer, S.; Petersen,
  S.~E.; Razavi, R.; and King, A.~P. 2021.
\newblock Fairness in cardiac MR image analysis: an investigation of bias due
  to data imbalance in deep learning based segmentation.
\newblock In \emph{International Conference on Medical Image Computing and
  Computer-Assisted Intervention}, 413--423. Springer.

\bibitem[{Ricci~Lara, Echeveste, and Ferrante(2022)}]{riccilara2022addressing}
Ricci~Lara, M.~A.; Echeveste, R.; and Ferrante, E. 2022.
\newblock Addressing fairness in artificial intelligence for medical imaging.
\newblock \emph{Nature Communications}, 13(1): 4581.

\bibitem[{Sagawa et~al.(2019)Sagawa, Koh, Hashimoto, and
  Liang}]{sagawa2020groupdro}
Sagawa, S.; Koh, P.~W.; Hashimoto, T.~B.; and Liang, P. 2019.
\newblock Distributionally robust neural networks for group shifts: On the
  importance of regularization for worst-case generalization.
\newblock \emph{arXiv preprint arXiv:1911.08731}.

\bibitem[{Sener and Koltun(2018)}]{sener2018multitask}
Sener, O.; and Koltun, V. 2018.
\newblock Multi-task learning as multi-objective optimization.
\newblock \emph{Advances in Neural Information Processing Systems}, 31.

\bibitem[{Seyyed-Kalantari et~al.(2021)Seyyed-Kalantari, Zhang, McDermott,
  Chen, and Ghassemi}]{seyyedkalantari2021underdiagnosis}
Seyyed-Kalantari, L.; Zhang, H.; McDermott, M.~B.; Chen, I.~Y.; and Ghassemi,
  M. 2021.
\newblock Underdiagnosis bias of artificial intelligence algorithms applied to
  chest radiographs in under-served patient populations.
\newblock \emph{Nature Medicine}, 27(12): 2176--2182.

\bibitem[{Shen et~al.(2025)Shen, Szeto, Li, Huang, and
  Arbel}]{shen2025exposing}
Shen, X.; Szeto, J.; Li, M.; Huang, H.; and Arbel, T. 2025.
\newblock Exposing and Mitigating Calibration Biases and Demographic Unfairness
  in MLLM Few-Shot In-Context Learning for Medical Image Classification.
\newblock In \emph{International Conference on Medical Image Computing and
  Computer-Assisted Intervention}, 226--236. Springer.

\bibitem[{Shui et~al.(2023)Shui, Szeto, Mehta, Arnold, and
  Arbel}]{shui2023mitigating}
Shui, C.; Szeto, J.; Mehta, R.; Arnold, D.~L.; and Arbel, T. 2023.
\newblock Mitigating calibration bias without fixed attribute grouping for
  improved fairness in medical imaging analysis.
\newblock In \emph{International Conference on Medical Image Computing and
  Computer-Assisted Intervention}, 189--198. Springer.

\bibitem[{Tartaglione, Barbano, and Grangetto(2021)}]{tartaglione2021end}
Tartaglione, E.; Barbano, C.~A.; and Grangetto, M. 2021.
\newblock End: Entangling and disentangling deep representations for bias
  correction.
\newblock In \emph{Proceedings of the IEEE/CVF Conference on Computer Vision
  and Pattern Recognition}, 13508--13517.

\bibitem[{Tschandl, Rosendahl, and Kittler(2018)}]{tschandl2018ham10000}
Tschandl, P.; Rosendahl, C.; and Kittler, H. 2018.
\newblock The HAM10000 dataset, a large collection of multi-source
  dermatoscopic images of common pigmented skin lesions.
\newblock \emph{Scientific Data}, 5(1): 180161.

\bibitem[{Wang et~al.(2020)Wang, Qinami, Karakozis, Genova, Nair, Hata, and
  Russakovsky}]{wang2020domainind}
Wang, Z.; Qinami, K.; Karakozis, I.~C.; Genova, K.; Nair, P.; Hata, K.; and
  Russakovsky, O. 2020.
\newblock Towards fairness in visual recognition: Effective strategies for bias
  mitigation.
\newblock In \emph{Proceedings of the IEEE/CVF Conference on Computer Vision
  and Pattern Recognition}, 8919--8928.

\bibitem[{Zhang et~al.(2022)Zhang, Dullerud, Roth, Oakden-Rayner, Pfohl, and
  Ghassemi}]{zhang2022cxrfairness}
Zhang, H.; Dullerud, N.; Roth, K.; Oakden-Rayner, L.; Pfohl, S.; and Ghassemi,
  M. 2022.
\newblock Improving the fairness of chest x-ray classifiers.
\newblock In \emph{Conference on Health, Inference, and Learning}, 204--233.
  PMLR.

\bibitem[{Zhuang et~al.(2022)Zhuang, Gong, Yuan, Cui, Adam, Dvornek, sekhar
  tatikonda, s~Duncan, and Liu}]{zhuang2022gsam}
Zhuang, J.; Gong, B.; Yuan, L.; Cui, Y.; Adam, H.; Dvornek, N.~C.; sekhar
  tatikonda; s~Duncan, J.; and Liu, T. 2022.
\newblock Surrogate Gap Minimization Improves Sharpness-Aware Training.
\newblock In \emph{International Conference on Learning Representations}.

\bibitem[{Zong, Yang, and Hospedales(2023)}]{zong2023medfair}
Zong, Y.; Yang, Y.; and Hospedales, T. 2023.
\newblock {MEDFAIR}: Benchmarking Fairness for Medical Imaging.
\newblock In \emph{The Eleventh International Conference on Learning
  Representations}.

\end{thebibliography}

\end{document}